\documentclass[11pt]{article}

\usepackage[margin=1in]{geometry}
\usepackage[T1]{fontenc}
\usepackage{lmodern}
\usepackage{microtype}
\usepackage{amsmath,amssymb,amsthm,mathtools}
\usepackage{booktabs}
\usepackage{enumitem}
\usepackage{xcolor}
\usepackage{tikz}
\usetikzlibrary{positioning,arrows.meta,calc,decorations.pathreplacing}
\usepackage[numbers,sort&compress]{natbib}
\usepackage[colorlinks=true,linkcolor=blue!55!black,citecolor=blue!55!black,urlcolor=blue!55!black]{hyperref}
\usepackage[capitalise,nameinlink,noabbrev]{cleveref}

\theoremstyle{plain}
\newtheorem{theorem}{Theorem}[section]
\newcommand{\newsharedtheorem}[2]{%
	\newtheorem{#1}[theorem]{#2}%
	\AddToHook{env/#1/begin}{\crefalias{theorem}{#1}}%
}
\newsharedtheorem{conjecture}{Conjecture}
\newsharedtheorem{corollary}{Corollary}
\newsharedtheorem{proposition}{Proposition}
\newsharedtheorem{lemma}{Lemma}
\theoremstyle{definition}
\newsharedtheorem{definition}{Definition}
\theoremstyle{remark}
\newsharedtheorem{remark}{Remark}
\numberwithin{equation}{section}
\crefname{conjecture}{Conjecture}{Conjectures}
\hypersetup{pdftitle={Horizon-free tabular reinforcement learning is harder than contextual bandits},pdfauthor={Yuanlong Chen}}

\newcommand{\E}{\mathbb{E}}
\renewcommand{\Pr}{\mathbb{P}}
\newcommand{\ind}{\mathbf{1}}
\newcommand{\cM}{\mathcal{M}}
\newcommand{\cX}{\mathcal{X}}
\newcommand{\cB}{\mathcal{B}}
\newcommand{\cG}{\mathcal{G}}
\newcommand{\cH}{\mathcal{H}}
\newcommand{\cF}{\mathcal{F}}
\newcommand{\cL}{\mathcal{L}}
\newcommand{\MR}{\mathfrak{R}}
\newcommand{\Reg}{\mathrm{Reg}}
\newcommand{\Otil}{\widetilde{O}}
\newcommand{\refep}{\mathrm{ref}}
\DeclareMathOperator{\CVaR}{CVaR}

\title{Horizon-free tabular reinforcement learning\\
	is harder than contextual bandits}
\author{Yuanlong Chen}
\date{}

\begin{document}
	\maketitle
	
	\begin{abstract}
		We study episodic tabular reinforcement learning with $S$ states, $A$ actions, time-homogeneous transitions and returns in $[0,1]$. In this horizon-free setting the minimax regret over $K$ episodes is now known to be of order $\sqrt{SAK}$ up to logarithmic factors, and in \cite{zhang2022horizon} it is asked whether $O(\sqrt{SAK})$ regret is achievable, as it is for stochastic contextual bandits with $S$ contexts and $A$ arms. We answer this question in the negative. For every $C$ there are $S$ and a horizon $H$ such that, for every $A\ge2$ and all sufficiently large $K$, every learner incurs regret above $C\sqrt{SAK}$ on some instance, both in expectation and with probability at least $0.9$. An additive term depending on $(S,A,H)$ does not help either, since $K$ can be arbitrarily large. With one extra state, the same construction gives both conclusions for conditional value at risk at every fixed level $\tau$, with $C\sqrt{SAK/\tau}$ in place of $C\sqrt{SAK}$. Our instances encode a context in the time remaining in the episode, so many contexts share the same states and every observation carries feedback for all of them. The separation grows only like $\sqrt{\ln\ln\ln S}$, and the exact order of the minimax regret remains open.
	\end{abstract}
	
	\section{Introduction}\label{sec:intro}
	
	Tabular episodic reinforcement learning (RL) is a basic setting in which a learner must both explore and plan. The learner interacts with an unknown Markov decision process (MDP) for $K$ episodes of $H$ steps, and its regret is the total amount by which the values of its policies fall short of the optimal value. We consider MDPs with $S$ states and $A$ actions whose transitions do not depend on the step, and we normalize rewards so that the return of every episode lies in $[0,1]$. Under this normalization a long horizon does not inflate the return. A natural comparison is with stochastic contextual bandits with $S$ contexts and $A$ arms. For $A\ge2$ and $K\ge SA$, the multi-armed bandit lower bound of \citet{auer2002nonstochastic}, applied in each context, gives worst-case expected regret $\Omega(\sqrt{SAK})$ even when the contexts are drawn independently and uniformly. We recall in \cref{sec:mdps} how the same bound applies to MDPs with known rewards.
	
	Whether one can remove all dependence on the horizon was open for several years. \citet{jiang2018open} conjectured that the sample complexity must grow polynomially with $H$ even under this normalization, and \citet{wang2020long} refuted the conjecture with a computationally inefficient algorithm whose sample complexity grows only logarithmically with $H$. \citet{zhang2021rl} gave an efficient algorithm that comes within logarithmic factors of the contextual-bandit rate in the leading term, still with a logarithmic dependence on $H$. For PAC sample complexity, \citet{li2021settling} removed the dependence on $H$ entirely at the price of an exponential dependence on $S$. Zhang, Ji and Du~\citep{zhang2022horizon} then gave the first polynomial-time algorithm with a regret bound independent of $H$. Most recently, \citet{zhou2026asymptotically} proved the high-probability bound $\Otil(\sqrt{SAK}+S^8A^3)$, where $\Otil$ hides logarithmic factors, so the leading term is now known up to logarithms.
	
	For contextual bandits even the logarithmic factors can be removed. Suppose we run the MOSS algorithm of \citet{audibert2009minimax} with a doubling trick separately in each context. Given the context sequence, a context $s$ that occurs $K_s$ times contributes $O(\sqrt{AK_s})$ to the expected regret. Summing over $s$ gives $O(\sqrt{SAK})$ by the Cauchy--Schwarz inequality. In the conclusion of their paper, \citet[\S6]{zhang2022horizon} ask whether some algorithm achieves $O(\sqrt{SAK})$ regret for tabular MDPs, and they note that a positive answer would make tabular MDPs as easy as contextual bandits in the minimax sense. They also propose a regret bound of the form $(\sqrt{SAK}+\mathrm{poly}(S,A))\,\mathrm{polylog}(S,A,K)$ as an intermediate goal,\footnote{This remark is in the arXiv version, \href{https://arxiv.org/pdf/2203.12922v2\#page=14}{arXiv:2203.12922v2}, p.~14.} which \citet{zhou2026asymptotically} have since achieved.
	
	What remains open is whether $\sqrt{SAK}$ can be attained up to a constant factor. We state it in expectation and, like the known upper bounds, with high probability. Here $\cM_{S,A,H}$ is the class of MDPs described above, $\Reg(K)$ is the sum of the $K$ gaps in policy value, $\MR(S,A,H,K)$ is the minimax expected regret, and $\Pr_{M,\cL}$ is the joint law of the learner's randomization and the $K$ trajectories that $\cL$ generates in $M$, all defined in \cref{sec:setting}.
	
	\begin{conjecture}[Log-free minimax regret]\label{conj:main}\leavevmode
		\begin{enumerate}[leftmargin=*,label=(\alph*)]
			\item \emph{In expectation.} There is a universal constant $C<\infty$ such that for all positive integers $S,A,H,K$,
			\[
			\MR(S,A,H,K)\le C\min\bigl\{K,\sqrt{SAK}\bigr\}.
			\]
			\item \emph{With high probability.} For every $\delta\in(0,1)$ there is a constant $C_\delta<\infty$ such that for all positive integers $S,A,H,K$ some learner $\cL$ satisfies, for every $M\in\cM_{S,A,H}$,
			\[
			\Pr_{M,\cL}\bigl(\Reg(K)\le C_\delta\min\bigl\{K,\sqrt{SAK}\bigr\}\bigr)\ \ge\ 1-\delta.
			\]
		\end{enumerate}
	\end{conjecture}
	
	Since each of the $K$ gaps in policy value lies in $[0,1]$, we always have $\Reg(K)\le K$ and hence $\MR\le K$, so the caps at $K$ only record this trivial bound. For $C,C_\delta\ge1$ the two parts are therefore equivalent to the same statements with $C\sqrt{SAK}$ and $C_\delta\sqrt{SAK}$ on the right. By Markov's inequality, part~(a) implies part~(b) with $C_\delta=2C/\delta$, so part~(b) is the weaker conjecture.
	
	\subsection{Main result}\label{sec:main-result}
	
	We show that both parts of \cref{conj:main} fail for every $A\ge2$, with the same $S$ and $H$ for all $A$. Our instances are indexed by the number $m$ of contexts that they encode in the time remaining in the episode (\cref{sec:overview}).
	
	\begin{theorem}\label{thm:main}
		For every power of two $m\ge2^{20}$ there are finite $S$ and $H$ with $H^8\le S$ such that for every $A\ge2$, every $K\ge K_m(A)$ and every learner $\cL$ there is an MDP $M\in\cM_{S,A,H}$ on which
		\begin{equation}\label{eq:main}
			\E_{M,\cL}\Reg(K)\ \ge\ \kappa\sqrt{SAK\ln m},\qquad
			\Pr_{M,\cL}\bigl(\Reg(K)\ge\kappa\sqrt{SAK\ln m}\bigr)\ \ge\ 0.9.
		\end{equation}
		Here $\E_{M,\cL}$ and $\Pr_{M,\cL}$ refer to the joint law of the learner's randomization and the $K$ trajectories that $\cL$ generates in $M$.
		Both bounds hold on the same $M$ for the realized regret $\sum_{t=1}^K(V^*(M)-G_t)$, where $G_t$ is the return of episode $t$. The probability bound holds for the two regrets simultaneously.
		The constant is $\kappa=\sqrt{10^{-5}}/(64\sqrt{200})$, and the threshold $K_m(A)$, given in \eqref{eq:gamma}, satisfies $K_m(A)=(A/2)K_m(2)$. The initial state and the rewards are deterministic, and at most one reward per episode is nonzero, so all the uncertainty lies in the transitions.
	\end{theorem}
	
	The first inequality gives $\MR(S,A,H,K)\ge\kappa\sqrt{SAK\ln m}$, and since $\ln m$ is unbounded, so is the ratio $\MR/\sqrt{SAK}$, which refutes \cref{conj:main}(a). The second refutes \cref{conj:main}(b) for every $\delta<0.9$. Given $C_\delta$, take $m$ with $\kappa\sqrt{\ln m}>C_\delta$. Then every learner, even one tuned to $\delta$, has $\Reg(K)\le C_\delta\sqrt{SAK}$ with probability at most $0.1<1-\delta$ on some instance. Since $\kappa$ is small, both refutations require $m$ to be very large, and we have made no attempt to optimize $\kappa$ or the range of $m$.
	
	We also point out that neither an additive term nor a burn-in period depending on $(S,A,H)$ helps. Given $C$, take $m$ with $\kappa\sqrt{\ln m}>C$. With $S$, $A$ and $H$ fixed, the bound $\kappa\sqrt{SAK\ln m}$ then exceeds $C\sqrt{SAK}$ plus any such term for all large enough $K$, and in particular for $K$ beyond any such burn-in period. Only the hard transition kernel changes with $K$, as usual for minimax lower bounds.
	
	The regret $\Reg(K)$ sums the gaps $V^*(M)-V^{\pi_t}(M)$ in mean return, where $\pi_t$ is the policy used in episode $t$. Replacing $V^{\pi_t}(M)$ by the observed return $G_t$ gives the realized regret and leaves the expectation unchanged. For the probability bound we first show that $\Reg(K)\ge1.02\kappa\sqrt{SAK\ln m}$ with probability at least $11/12$. The extra $2\%$ suffices to cover the fluctuations of the realized regret about $\Reg(K)$, by the Azuma--Hoeffding inequality.
	
	Our separation acts on the leading term, by a factor of order $\sqrt{\ln m}$. This is a different kind of separation from the one suggested by \citet{zhou2026asymptotically}, who propose to prove a lower bound on the additive term, such as $\Omega(S^{1+\alpha}A)$ for some $\alpha>0$. The factor also grows slowly: along our construction $\ln\ln\ln S=(2+o(1))\ln m$ by \cref{lem:size}, so in terms of $S$ the bound in \eqref{eq:main} reads $(\kappa/\sqrt2-o(1))\sqrt{SAK\ln\ln\ln S}$. Since such a factor is hidden by the $\Otil$ notation, \cref{thm:main} does not decide whether $\Otil(\sqrt{SAK})$ regret is achievable, which is their main open question.
	
	A bound without logarithmic factors is known under a different normalization. \citet{zamir2026closing} prove the bound $O(\sqrt{H^3SAK})$ for large $K$ when the transitions may depend on the step and every reward, rather than the return, lies in $[0,1]$. Our instances satisfy these assumptions too, but there is no conflict with \cref{thm:main}: on our instances $H^{3/2}$ is far larger than $\sqrt{\ln m}$, so their bound lies far above ours.
	
	\subsection{CVaR regret}\label{sec:cvar-intro}
	
	The same question can be asked for risk-sensitive objectives. For $\tau\in(0,1]$, the static conditional value at risk $\CVaR_\tau$ of the return, which is applied once to the whole episode rather than step by step, is the mean of its lowest $\tau$-fraction, and $\tau=1$ gives the mean. \citet{bastani2022regret} give the first regret bounds for this objective. \citet{wang2023near} prove a minimax lower bound of order $\sqrt{SAK/\tau}$ for CVaR regret (for $\tau<1/2$, $A\ge2$ and large $K$) and attain it up to logarithmic factors when the return has a density bounded below; \citet{chen2026continuity} removes this assumption for the leading term. With $\Reg_\tau(K)$ the sum of the $K$ gaps in CVaR and $\MR_\tau$ the minimax expected CVaR regret, both defined in \eqref{eq:minimax}, the natural log-free analogue of \cref{conj:main} can be stated as follows.
	
	\begin{conjecture}[Log-free CVaR regret]\label{conj:cvar}\leavevmode
		\begin{enumerate}[leftmargin=*,label=(\alph*)]
			\item \emph{In expectation.} There is a universal constant $C<\infty$ such that for all positive integers $S,A,H,K$ and all $\tau\in(0,1]$,
			\[
			\MR_\tau(S,A,H,K)\le C\min\bigl\{K,\sqrt{SAK/\tau}\bigr\}.
			\]
			\item \emph{With high probability.} For every $\delta\in(0,1)$ there is a constant $C_\delta<\infty$ such that for all positive integers $S,A,H,K$ and all $\tau\in(0,1]$ some learner $\cL$ satisfies, for every $M\in\cM_{S,A,H}$,
			\[
			\Pr_{M,\cL}\bigl(\Reg_\tau(K)\le C_\delta\min\bigl\{K,\sqrt{SAK/\tau}\bigr\}\bigr)\ \ge\ 1-\delta.
			\]
		\end{enumerate}
	\end{conjecture}
	
	Both parts of \cref{conj:cvar} fail as well, even for a single fixed level $\tau$. To show this, we add one state to the instances of \cref{thm:main}: with probability $1-\tau$ the episode moves there at once and receives reward $1$, and otherwise it runs as before.
	
	\begin{corollary}\label{cor:cvar}
		For every power of two $m\ge2^{20}$ there are finite $S$ and $H$ with $H^8\le S$ such that for every $A\ge2$, every $\tau\in(0,1]$, every $K\ge K_m(A)/\tau$ and every learner $\cL$ there is an MDP $M\in\cM_{S,A,H}$ on which
		\[
		\E_{M,\cL}\Reg_\tau(K)\ \ge\ \kappa\sqrt{SAK\ln(m)/\tau},\qquad
		\Pr_{M,\cL}\bigl(\Reg_\tau(K)\ge\kappa\sqrt{SAK\ln(m)/\tau}\bigr)\ \ge\ 0.9.
		\]
	\end{corollary}
	
	As for \cref{thm:main}, the first bound refutes \cref{conj:cvar}(a), and the second refutes \cref{conj:cvar}(b) for every $\delta<0.9$.
	
	The rest of the paper is organized as follows. \Cref{sec:related} reviews related work, and \cref{sec:overview} outlines the main idea of the proof. \Cref{sec:setting} formalizes the horizon-free setting and defines the CVaR objective, the regret and its minimax value. \Cref{sec:construction} builds the hard instances and counts their states, \cref{sec:proof} proves \cref{thm:main}, and \cref{sec:cvar} derives \cref{cor:cvar}. Finally, \cref{sec:discussion} explains why the separation grows so slowly and discusses open questions.
	
	\section{Related work}\label{sec:related}
	
	Tabular RL is known to be harder than contextual bandits in other senses: for gap-dependent regret~\citep{xu2021fine}, and for instance-dependent policy identification, where estimating only the differences between policies suffices for contextual bandits but not for tabular RL~\citep{narang2024sample}. Closest to our question, \citet{ji2024horizon} show that horizon-free learning with adversarial rewards must pay factors of $\log S$ and $\log A$. Their lower bounds come from a reduction to prediction with expert advice, and for tabular MDPs they stay below $\sqrt{SAK}$. For time-homogeneous MDPs with returns in $[0,1]$, Zhou, Zhang and Du~\citep[Theorem~12]{zhou2023sharp} prove a lower bound of order $\sqrt{SAK}$ on the expected regret for $K\ge SA$, which matches the contextual-bandit rate. To our knowledge, \cref{thm:main} is the first lower bound above this rate in the tabular horizon-free setting with stochastic rewards.
	
	Logarithmic factors are known to be necessary in some bandit problems. In adversarial bandits with expert advice the logarithmic factor comes from the number $n$ of experts. With $A\ge2$ arms, $n\ge2A$ experts and $T\ge A\ln(n/A)$ rounds, \citet{chase2026tight} show that the minimax expected regret is of order $\sqrt{AT\ln(n/A)}$. In pure exploration, \citet{simchowitz2017simulator} prove instance-dependent lower bounds with such logarithmic factors for identifying the best $k$ arms. In our construction the factor has a different source (\cref{sec:overview}). Many contexts share the same states, and a few pulls of an arm do not reveal which of them it favors.
	
	\section{Proof idea}\label{sec:overview}
	
	In this section we outline the main idea behind the proof. We first explain where a logarithmic factor can come from, and then why a tabular MDP can afford it while a contextual bandit cannot.
	
	Consider a bandit problem with $m$ contexts that share a set of $N_A$ arms: in each round a context is drawn uniformly at random and shown to the learner, which then pulls an arm. Each pull reveals a whole sign vector $y\in\{-1,1\}^m$, one coordinate for each context, as in contextual bandits with complete cross-learning~\citep{balseiro2019contextual}. Most arms produce fair signs, but an arm that is good for context $j$ raises the mean of coordinate $j$ by a small bias $\gamma>0$, and a learner in context $j$ receives the sign $y_j$ as its reward. Every pull is informative about all contexts. Even so, a few pulls of an arm do not reveal which coordinate, if any, is biased. A $\chi^2$ computation shows that about $\ln(m)/\gamma^2$ pulls are needed, against $1/\gamma^2$ when the coordinate is known (\cref{lem:search}), and the same mechanism produces the logarithmic factors in the grouped bandits of \citet{chen2024interpolating}.
	
	In a contextual bandit this logarithmic factor gives no separation. There are $mN_A$ context--arm pairs, so the lower bound of order $\sqrt{N_AK\ln m}$ from this argument falls below the benchmark $\sqrt{mN_AK}$. In our MDP we let all $m$ contexts share the same states. We draw the context $j$ at the start of the episode and vary the time spent in the reset so that the learner can reach the same state with different amounts of time left. An action at this state has the same transition law in every context, but the value of its successors can depend on the remaining time.

	How can we use this dependence to reward the learner for $y_j$? After seeing $y$, the learner chooses an index $r$, which we call its \emph{report},\footnote{We borrow the term from mechanism design in game theory, in which agents report private information to a mechanism, and a report is called truthful if it matches that information.} and we add $y_r$ to a running score. We repeat this decision over $L$ layers, with reports $r_0,\dots,r_{L-1}$, and ask for one last report $r_L$ at the terminal layer. The only nonzero reward comes at the end and increases with the last report and the final score.

	The waiting times between decisions, which we call the \emph{clock}, determine whether the episode reaches this reward in time. The current context $p$ starts at the reset context $j$. A report $r\le p$ makes $r$ the new current context, while a report $r>p$ puts the reward out of reach. Thus the episode is rewarded exactly when
	\[
	j\ge r_0\ge r_1\ge\cdots\ge r_L.
	\]
	For example, if $j=3$ and the learner reports $2$ to take advantage of a positive $y_2$, it can never again report $3$ and still collect the reward.

	Lowering the last report by one costs $1/(4m)$, and each point of score is worth $1/(32m)$. By reporting a smaller index the learner thus gives up at least eight points to gain at most two by switching signs. We choose $\gamma$ small enough that even the expected gain from all future good pulls under truthful reporting is less than one point. A backward induction then shows that it is optimal to report the current context at every layer (\cref{lem:value}).\footnote{The clock and the final reward act like a proper scoring rule~\citep{gneiting2007strictly}, except that the learner reports a context it already knows rather than a belief.}

	To make up for the small value of a single sign, we take $L=m^2$ layers. We draw the initial score uniformly from $\{-m,\dots,m\}$ and freeze it at $\pm4m$ to keep the reward in $[0,1]$. Under truthful reporting each pull adds $y_j$ until the score freezes. With $\gamma\le m^{-4}$, the fluctuations have scale $m$ and the total drift is at most $L\gamma\le m^{-2}$. Since the score starts at least $3m$ from either boundary, it stays live for most of the layers on average. Each good pull while the score is live contributes $\gamma/(32m)$ in expectation to the final reward. For an arbitrary policy we still get an upper bound on its value by counting such pulls up to and including the first false report (\cref{lem:decomp}).

	It remains to count the arms. Each decision is made in one of $D$ groups of states, shared by the $m$ contexts. A group records the layer, the score and a mode that sets the scale of the waiting times. In a group the learner follows a binary tree to one of $N$ leaves and then takes one of $A$ actions, and, as in the hard instances of \citet[\S3.1]{domingues2021episodic}, a leaf together with an action forms an arm. A group thus has $N_A=AN$ arms, all with the same successor states, so a larger $A$ costs no extra states or steps. The $DN$ leaves make up a constant fraction of the $S$ states, and hence $DN_A\asymp SA$.
	
	Could the learner keep visiting the few groups where it has already found good arms? We spread the visits over many groups by randomizing the initial mode of the clock as well as the initial score. Suppose for a moment that all signs are fair. We can then draw one sign vector per layer in advance, since the choice of arm has no effect on its law. Given these vectors and the context $j$, we can work backwards from a group to recover the initial mode and score, provided the score is still live and all earlier reports were truthful. These are precisely the visits that enter the bound on the learner's value. There are order $D/L$ groups per layer, and at the reset we choose uniformly among order $D/L$ combinations of mode and score, independently of $j$. Thus the probability of such a visit to any given group--context pair is $O(L/(Dm))$.

	We can therefore turn a policy into a way of guessing good arms. For each pair, we draw a guess from the distribution of the arm the policy would choose on such a visit. Each pair contributes at most $O(L/(Dm))$ times the probability of a correct guess to the expected count. To reach order $L$ we must therefore guess correctly for a constant fraction of the $Dm$ pairs on average. \Cref{prop:one-episode} makes this argument precise and shows that replacing the signs by fair ones in a single episode costs us a factor of at most $(1+\gamma)^L$.

	By \cref{lem:search}, finding good arms for so many pairs takes order $DN_A\ln(m)/\gamma^2$ pulls. The learner has only $KL$ pulls in $K$ episodes. An informed policy knows which arms are good for each context and can choose one whenever it is available. Taking $\gamma^2$ to be a small constant times $DN_A\ln(m)/(KL)$ gives this policy an advantage of order $L$ in expected count, averaged over the labels. Each good pull is worth $\gamma/(32m)$, so the regret lower bound is of order
	\[
	Km\gamma\asymp\sqrt{DN_AK\ln m}\asymp\sqrt{SAK\ln m}.
	\]

	To get the probability bound on the same instance, we evaluate each policy by its expected count in a fresh episode. The learner's policies depend on its past observations, so the sum of these expected counts is itself random. We pick an instance on which the informed policy keeps a large advantage even over twelve times the mean of this sum. Markov's inequality then gives the probability bound for policy regret, with enough room to cover the fluctuations of realized regret.

	For CVaR we put one state in front of the construction. With probability $1-\tau$ the episode receives reward $1$ right away, and with probability $\tau$ it enters the instance above. The CVaR of any policy then equals its mean return on the second branch, so the learner incurs regret in every episode but learns only in a $\tau$-fraction of them on average.
	
	\section{Preliminaries}\label{sec:setting}
	
	We write $[n]=\{1,\dots,n\}$ and $x_+=\max\{x,0\}$, and we use $\ln$ for the natural logarithm and $\log_2$ for the binary one.
	
	\subsection{Episodic MDPs}\label{sec:mdps}
	
	An episodic MDP with $S$ states, $A$ actions and horizon $H$ consists of a finite set of $S$ states, the action set $[A]$, an initial-state distribution, a transition kernel, which assigns a law on the next state to each state $s$ and action $a$, and reward distributions on $[0,\infty)$, one for each pair $(s,a)$. An episode starts in a state drawn from the initial-state distribution and lasts $H$ steps. At each step the learner observes the current state $s$ and chooses an action $a$. It then receives a reward drawn from the reward distribution of $(s,a)$ and moves to a next state drawn from the kernel at $(s,a)$, and given the past, the reward and the next state are independent. The \emph{trajectory} of the episode is the sequence of its states, actions and rewards, and its \emph{return} $G$ is the sum of its $H$ rewards.
	
	We assume throughout the paper that the kernel and the reward distributions are \emph{time-homogeneous}, that is, they depend on the current state and action but not on the step. Let $\cM_{S,A,H}$ be the class of such MDPs in which the return lies in $[0,1]$ almost surely under every policy. Since rewards are nonnegative, this is the bounded-total-reward condition of \citet[Assumption~1]{zhang2022horizon}.
	
	To see how contextual bandits fit into this setting even when the learner knows the rewards, take $S\ge3$ and a bandit with $S-2$ contexts, $A$ arms and Bernoulli rewards. The context is the initial state. With the success probability of the chosen arm in this context, the episode moves to a state that pays $1$ and then enters a zero-reward absorbing state. On failure it goes straight to the absorbing state. This gives an MDP in $\cM_{S,A,H}$ for any $H\ge2$. Averaging over the initial state in each episode, we see that the expected regret is the expected sum of the gaps in mean reward between the best arm in the context drawn and the arm chosen.
	
	For completeness, suppose $A\ge2$ and $K\ge(S-2)A$, and draw the contexts independently and uniformly. Each context occurs $\mu=K/(S-2)$ times on average. Put $n=\lfloor\mu/2\rfloor$ and in each context independently draw a bandit from the distribution of \citet[Appendix~A]{auer2002nonstochastic} for $n$ pulls, with one uniformly chosen arm of higher mean. If $N$ counts the visits to a given context, then $\E N^2\le\mu^2+\mu$, so by the Cauchy--Schwarz inequality
	\[
	\frac{\mu}{2}\le\E\bigl[N\ind\{N\ge n\}\bigr]\le\sqrt{(\mu^2+\mu)\Pr(N\ge n)}.
	\]
	Thus $\Pr(N\ge n)\ge1/6$. For any fixed context sequence with at least $n$ such visits, the learner's interactions in all other contexts can be simulated with randomness independent of the bandit in the given context. The expected regret on the first $n$ visits is therefore at least a constant times $\min\{n,\sqrt{An}\}$, which is of order $\sqrt{A\mu}$ since $n\ge\mu/4$ and $\mu\ge A$. Averaging over the context sequence and summing over the $S-2$ contexts gives the lower bound $\Omega(\sqrt{SAK})$.
	
	Both restrictions in the definition of $\cM_{S,A,H}$ are needed for a regret bound that does not grow with $H$. If each reward, rather than the return, lies in $[0,1]$, the return can be as large as $H$, as under the normalization of \citet{zamir2026closing}. If the kernel may depend on the step, rescaling the lower bound of order $\sqrt{H^3SAK}$ that \citet{domingues2021episodic} prove for rewards in $[0,1]$ gives a lower bound of order $\sqrt{HSAK}$ even when the return lies in $[0,1]$.
	
	\subsection{Policies and values}\label{sec:policies}
	
	A \emph{policy} maps the history of the current episode, that is, its states, actions and rewards so far, ending with the current state, to a distribution over actions. The history records how many steps have been taken, so policies may depend on the step even though the MDP does not. A policy is \emph{Markov} if it depends on the history only through the step and the current state, as the policies of \citet[\S2]{zhang2022horizon} do. A policy $\pi$ and an MDP $M$ determine a law on trajectories, and we write $\E_M^\pi$ for the corresponding expectation.
	
	For $\tau\in(0,1]$ we measure a policy $\pi$ in $M$ by the static lower-tail CVaR of its return,
	\begin{equation}\label{eq:cvar}
		V_\tau^\pi(M)=\CVaR_\tau(G)=\sup_{0\le z\le1}\Bigl\{z-\frac1\tau\,\E_M^\pi\bigl[(z-G)_+\bigr]\Bigr\},\qquad V_\tau^*(M)=\sup_\pi V_\tau^\pi(M),
	\end{equation}
	where the expectation is over a whole episode, including the initial state and the randomization of $\pi$. This is the variational formula of \citet{rockafellar2002conditional}, written for a reward rather than a loss. Restricting $z$ to $[0,1]$ loses nothing, because $G\in[0,1]$ and the supremum is attained at a $\tau$-quantile of $G$. If the law of $G$ has no atoms, $\CVaR_\tau(G)$ is the conditional mean of $G$ given that $G$ is at most its $\tau$-quantile, an event of probability $\tau$. If it has atoms, \eqref{eq:cvar} counts only the part of the atom at the quantile that is needed to make up probability $\tau$. In both cases $\CVaR_\tau(G)$ is the mean of the lowest $\tau$-fraction of the return. The CVaR is \emph{static} because it is applied once, to the return of the whole episode, rather than step by step. For $\tau=1$ the supremum is attained at $z=1$, so $V_1^\pi(M)=\E_M^\pi[G]$ is the mean return, and we write $V^\pi=V_1^\pi$ and $V^*=V_1^*$.
	
	For the mean return nothing is lost by using Markov policies, since by dynamic programming over the step and the state some deterministic Markov policy attains $V^*(M)$. For $\tau<1$ this fails in general, because an optimal policy may need to depend on the rewards collected so far, and this is why we allow policies to depend on the whole history.
	
	\subsection{Learners and regret}\label{sec:regret}
	
	A learner interacts with an unknown $M\in\cM_{S,A,H}$ for $K$ episodes. It knows $S$, $A$, $H$, $K$, the level $\tau$, the initial-state distribution and the reward distributions, but not the kernel. Before episode $t\in[K]$ it selects a policy $\pi_t$, possibly at random, as a function of the trajectories of episodes $1,\dots,t-1$ and of its own randomness, and episode $t$ then runs under $\pi_t$ from an independently drawn initial state. We write $\Pr_{M,\cL}$ for the joint law of the learner's randomness and the $K$ trajectories that a learner $\cL$ generates in $M$, and $\E_{M,\cL}$ for the corresponding expectation. In our lower bounds the learner is told even more, namely everything about the instance except the labels of \cref{sec:labels}, and this only strengthens the bounds.
	
	The regret over $K$ episodes and the minimax expected regret are defined as 
	\begin{equation}\label{eq:minimax}
		\Reg_\tau(K)=\sum_{t=1}^K\bigl[V_\tau^*(M)-V_\tau^{\pi_t}(M)\bigr],\qquad
		\MR_\tau(S,A,H,K)=\inf_{\cL}\ \sup_{M\in\cM_{S,A,H}}\ \E_{M,\cL}\Reg_\tau(K),
	\end{equation}
	where the infimum is over all learners $\cL$. We write $\Reg=\Reg_1$ and $\MR=\MR_1$. Each summand lies in $[0,1]$, so $\MR_\tau\le K$. A lower bound on $\MR_\tau$ thus requires, for each learner, one MDP in $\cM_{S,A,H}$ on which its expected regret is large, and this MDP may depend on the learner and on $K$.
	
	The regret $\Reg_\tau(K)$ is random, because the policies depend on the observed trajectories and on the learner's randomness, but each policy is evaluated on a fresh episode. The summand for episode $t$ is the gap in the CVaR of a new episode under $\pi_t$, not in the return $G_t$ that episode $t$ actually produced. For $\tau=1$ the realized regret $\sum_{t=1}^K(V^*(M)-G_t)$ has the same expectation, and we show in \cref{sec:proof-main} that the same probability bound holds for both regrets.
	
	\citet[\S2]{zhang2022horizon} assume known deterministic rewards and Markov policies, and they sum, over the episodes, the gap between the optimal and the achieved expected return from the initial state of each episode. In our instances every episode starts in the same state $s_0$, the context is drawn on the first transition, and the rewards are deterministic, so $\Reg(K)$ coincides with their regret, and our lower bounds apply in their framework, where learners use Markov policies.
	
	\section{The hard instances}\label{sec:construction}
	
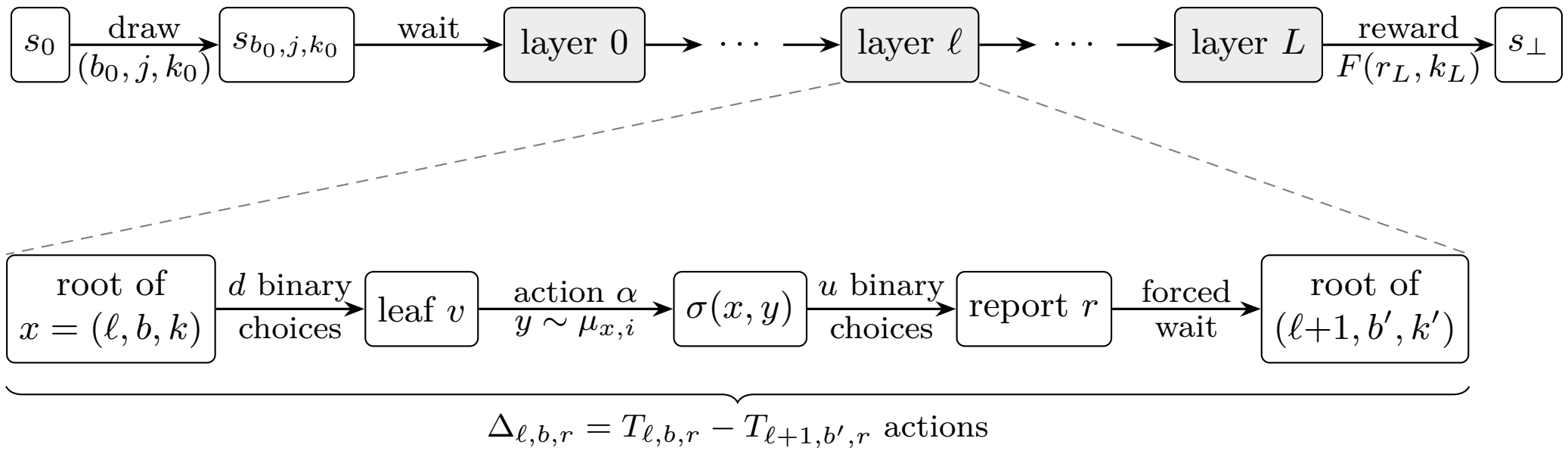
\begin{figure}[!ht]
		\centering
		\begin{tikzpicture}[
			font=\footnotesize,
			st/.style={draw, rounded corners=2pt, minimum height=6.5mm, inner xsep=3pt, align=center, fill=white},
			ly/.style={draw, rounded corners=2pt, minimum height=6.5mm, inner xsep=4pt, fill=black!7},
			ar/.style={-{Stealth[length=1.8mm]}, semithick},
			lab/.style={font=\scriptsize, inner sep=1.5pt}
			]
			\node[st] (s0) {$s_0$};
			\node[st, right=13mm of s0] (rs) {$s_{b_0,j,k_0}$};
			\node[ly, right=13mm of rs] (L0) {layer $0$};
			\node[right=5mm of L0] (d1) {$\cdots$};
			\node[ly, right=5mm of d1] (Ll) {layer $\ell$};
			\node[right=5mm of Ll] (d2) {$\cdots$};
			\node[ly, right=5mm of d2] (LL) {layer $L$};
			\node[st, right=15mm of LL] (bot) {$s_\perp$};
			\draw[ar] (s0) -- node[lab, above] {draw} node[lab, below] {$(b_0,j,k_0)$} (rs);
			\draw[ar] (rs) -- node[lab, above] {wait} (L0);
			\draw[ar] (L0) -- (d1);
			\draw[ar] (d1) -- (Ll);
			\draw[ar] (Ll) -- (d2);
			\draw[ar] (d2) -- (LL);
			\draw[ar] (LL) -- node[lab, above] {reward} node[lab, below] {$F(r_L,k_L)$} (bot);
			\node[st, below=15mm of s0, anchor=north west, xshift=-3mm] (root) {root of\\$x=(\ell,b,k)$};
			\node[st, right=13mm of root] (leaf) {leaf $v$};
			\node[st, right=17mm of leaf] (sig) {$\sigma(x,y)$};
			\node[st, right=13mm of sig] (rep) {report $r$};
			\node[st, right=13mm of rep] (nxt) {root of\\$(\ell{+}1,b',k')$};
			\draw[ar] (root) -- node[lab, above] {$d$ binary} node[lab, below] {choices} (leaf);
			\draw[ar] (leaf) -- node[lab, above] {action $\alpha$} node[lab, below] {$y\sim\mu_{x,i}$} (sig);
			\draw[ar] (sig) -- node[lab, above] {$u$ binary} node[lab, below] {choices} (rep);
			\draw[ar] (rep) -- node[lab, above] {forced} node[lab, below] {wait} (nxt);
			\draw[densely dashed, black!50] (Ll.south west) -- (root.north west);
			\draw[densely dashed, black!50] (Ll.south east) -- (nxt.north east);
			\draw[decorate, decoration={brace, amplitude=4pt, mirror}] ([yshift=-2mm]root.south west) -- ([yshift=-2mm]nxt.south east)
			node[midway, below=5pt, lab] {$\Delta_{\ell,b,r}=T_{\ell,b,r}-T_{\ell+1,b',r}$ actions};
		\end{tikzpicture}
		\caption{An episode of $M_\Lambda$. The top row shows the reset, the layers and the final reward, which is received only if enough time remains. The bottom row shows one active layer at $x=(\ell,b,k)$. Action $\alpha$ at leaf $v$ pulls arm $i=A(v-1)+\alpha$, which draws $y$. The report $r$ determines $b'$, and with the sign $y_r$ also $k'$, by \eqref{eq:update}. Only the laws $\mu_{x,i}$ are unknown.}
		\label{fig:episode}
	\end{figure}

	Fix a power of two $m\ge2^{20}$ and an integer $A\ge2$. We now turn the overview into a family $\{M_\Lambda\}$ of MDPs with action set $[A]$, indexed by labels $\Lambda$ that determine the only unknown transitions. After the reset, an episode passes through layers $\ell=0,1,\dots,L$. At each active layer $\ell<L$ the learner selects one of $N_A=AN$ arms, observes a sign vector and reports an index. At the terminal layer $L$ it reports once more and may receive the final reward. Each layer ends with a chain of waiting states, and these chains implement the clock. \Cref{fig:episode} shows the structure of an episode, and \cref{tab:params} lists all parameters of the construction.
	
	The clock has to meet two requirements. A lower report saves time, but the learner must never save enough to raise its report later. A higher report must cost so much time that even the lowest subsequent reports cannot bring the reward back within reach. To achieve both, we give each context a target for the time remaining at each layer. A \emph{mode} $b$ sets the scale of the gaps between targets. After a report $r$, we adjust the mode so that at the next layer the target for $r$ is close to the smallest target and the gap to $r+1$, if $r<m$, is large (\cref{lem:clock}).
	
	\begin{table}[!ht]
		\centering
		\caption{Parameters of the construction for a power of two $m\ge2^{20}$, $A\ge2$ and $0\le\ell\le L$.}
		\label{tab:params}
		\begin{tabular}{@{}lll@{}}
			\toprule
			Symbol & Value & Role \\
			\midrule
			$L$ & $m^2$ & number of active layers \\
			$c_\ell$ & $2(4m)^\ell$ & spacing of the clock at layer $\ell$ \\
			$B$ & $10mc_L=20m(4m)^{m^2}$ & number of reset modes \\
			$R$ & $16m$ & base of the clock \\
			$W$ & $R^{2B+mc_L+2}$ & time scale; a layer lasts about $2W$ actions \\
			$N$ & $W^8$ & number of leaves in each active group \\
			$N_A$ & $AN$ & number of arms in each active group \\
			$d$, $u$ & $\log_2N$, $\log_2m$ & depths of the two binary trees \\
			$\gamma$ & see \eqref{eq:gamma} & bias of a good arm \\
			\bottomrule
		\end{tabular}
	\end{table}
	
	\subsection{Parameters and groups}\label{sec:params}
	
	The construction uses the following parameters, whose roles are listed in \cref{tab:params}. Let
	\begin{equation}\label{eq:params}
		L=m^2,\quad c_0=2,\quad c_{\ell+1}=4mc_\ell,\quad B=10mc_L,\quad R=16m,\quad W=R^{2B+mc_L+2},\quad N=W^8,
	\end{equation}
	and let $N_A=AN$, $d=\log_2N$ and $u=\log_2m$. Since $N$ and $m$ are powers of two, the depths $d$ and $u$ are integers, and neither depends on $A$. The time scale $W$ sets the length of a layer, and $N=W^8$ makes the leaves of the active groups a constant fraction of all states (\cref{lem:size}).
	
	A \emph{group} is a triple $x=(\ell,b,k)$ of integers with layer $0\le\ell\le L$, mode $b\in\cB_\ell=\{B-2mc_\ell,\dots,2B-1\}$ and score $-4m\le k\le4m$. It is \emph{active} if $\ell<L$ and \emph{terminal} if $\ell=L$. All contexts that reach the same group use the same states (\cref{rem:shared}). We write $\cX$ for the set of active groups and $D=|\cX|$. Since $2mc_\ell\le2mc_L=B/5$, each layer has between $B$ and $1.2B$ modes, and there are $8m+1$ scores, so
	\begin{equation}\label{eq:D}
		8LBm\le D\le11LBm.
	\end{equation}
	
	\subsection{Target times}\label{sec:targets}
	
	The \emph{remaining time} at a step of an episode is the number of actions left, counting the one about to be taken. Since groups do not record the context, we encode it in the remaining time with which a group is entered. Each layer will last about $2W$ actions, so a learner that enters layer $\ell$ on time has about $P_\ell=2W(L-\ell+1)$ actions left. On top of this base, the exact remaining time carries an offset that encodes the context. Consecutive contexts are separated by gaps $R^{b+c_\ell j}$, which grow by the factor $R^{c_\ell}$ from one context to the next, so that each gap exceeds the sum of all smaller ones. \Cref{lem:clock} uses this to tell reports above the context from reports below it. Precisely, for $0\le\ell\le L$, $b\in\cB_\ell$ and $j\in[m]$ let
	\begin{equation}\label{eq:targets}
		P_\ell=2W(L-\ell+1),\qquad O_{\ell,b,j}=\sum_{q=2}^{j}R^{b+c_\ell q},\qquad T_{\ell,b,j}=P_\ell+O_{\ell,b,j},
	\end{equation}
	so that $O_{\ell,b,1}=0$, and let $H=1+P_0+2W$, which leaves room for the reset before layer~$0$. The targets $T_{\ell,b,1}<\dots<T_{\ell,b,m}$ have gaps $T_{\ell,b,j}-T_{\ell,b,j-1}=R^{b+c_\ell j}$. Since $b+c_\ell j\le2B-1+mc_L$ and $R^{c_\ell}\ge4$,
	\begin{equation}\label{eq:offset}
		0\le O_{\ell,b,j}<2R^{2B-1+mc_L}=2W/R^3.
	\end{equation}
	A group entered with remaining time close to $T_{\ell,b,j}$ will behave as if it belonged to context $j$, although nothing in the state refers to $j$.
	
	\subsection{Transitions and rewards}\label{sec:transitions}
	
	We now give the states and transitions that realize these targets. All rewards are deterministic. The only random transitions are the reset, whose law is known, and the arm pulls at the leaves of the arm trees defined in~(b), whose laws are unknown. We call a state \emph{forced} if all $A$ actions have the same reward and transition law. Since every state has only the $A$ actions, the learner chooses among many arms, or among the $m$ reports, by walking down a binary tree, whose shape does not depend on $A$, so neither do the states and the horizon. Every binary tree below has all its leaves at the same depth, its nodes are new states that no other part of the construction uses, and its leaves are numbered from left to right. At every internal node, action $1$ leads to the left child and actions $2,\dots,A$ lead to the right child.
	\begin{enumerate}[leftmargin=*,label=(\alph*)]
		\item \emph{Reset.} The initial state $s_0$ is forced, pays $0$, and moves to a state $s_{b_0,j,k_0}$, where the \emph{reset triple} $(b_0,j,k_0)$ is uniform on $\{B,\dots,2B-1\}\times[m]\times\{-m,\dots,m\}$. The random mode $b_0$ and initial score $k_0$ spread the visits of an episode over many groups, which step~2 of the proof of \cref{prop:one-episode} uses. From $s_{b_0,j,k_0}$ a chain of forced zero-reward states leads to the root of the group $(0,b_0,k_0)$, which is entered with remaining time exactly $T_{0,b_0,j}$; by \eqref{eq:offset} the chain has between $W$ and $2W$ states. The state $s_{b_0,j,k_0}$ reveals the reset context $j$ to the learner. For fixed $b_0$ and $k_0$, all $m$ chains lead to the same root at different times.
		\item \emph{Active layer} at a group $x=(\ell,b,k)$ with $\ell<L$. The root of $x$ is the root of a binary tree of depth $d$, the \emph{arm tree}, whose leaves we number $v\in[N]$. At leaf $v$, action $\alpha\in[A]$ pulls the \emph{arm} $(x,i)$ with $i=A(v-1)+\alpha\in[N_A]$. The pull draws a sign vector $y$ from the unknown law $\mu_{x,i}$ specified below and moves to a state $\sigma(x,y)$, which records $y$ for the score update below and is the same for all arms of $x$.
		
		Rooted at $\sigma(x,y)$, a binary tree of depth $u$, the \emph{report tree}, selects a \emph{report} $r\in[m]$, the number of the leaf reached, and this leaf starts a chain of forced zero-reward states leading to the root of the group $(\ell+1,b',k')$, where
		\begin{equation}\label{eq:update}
			b'=b-(c_{\ell+1}-c_\ell)\,r-c_{\ell+1}/4,\qquad k'=k+I(k)\,y_r,\qquad I(k)=\ind\{|k|<4m\}.
		\end{equation}
		The length of the chain is chosen so that this root is reached exactly
		\begin{equation}\label{eq:duration}
			\Delta_{\ell,b,r}=T_{\ell,b,r}-T_{\ell+1,b',r}=2W+O_{\ell,b,r}-O_{\ell+1,b',r}
		\end{equation}
		actions after the root of $x$. Thus if the current context is $p$ and the remaining time at $x$ is $T_{\ell,b,p}+\theta$, the next root is entered with $T_{\ell+1,b',r}+\theta'$ actions left, where $\theta'=\theta+T_{\ell,b,p}-T_{\ell,b,r}$. Reporting $p$ preserves the slack $\theta$. A lower report adds to it, while a higher report leaves too little time even for the smallest target at the next layer (\cref{lem:clock}).
		\item \emph{Terminal layer} at a group $x=(L,b,k)$. The root of $x$ is the root of a report tree, which selects a report $r$ in the same way, and its leaf starts a chain of forced states whose last action is the $T_{L,b,r}$-th action counted from the root of $x$. That action yields the final reward
		\begin{equation}\label{eq:payment}
			F(r,k)=\frac12+\frac{r}{4m}+\frac{k}{32m}\ \in\ \Bigl[\frac38,\frac78\Bigr]
		\end{equation}
		and moves to a zero-reward absorbing state $s_\perp$. If fewer than $T_{L,b,r}$ actions remain at the root of $x$, the episode ends before the final reward.
	\end{enumerate}
	All other rewards are zero. Every episode therefore has at most one nonzero reward and $G\in[0,7/8]$, and no transition or reward depends on the step. Rule~(b) is well defined. The score stays in $[-4m,4m]$ and freezes at either end, and we call it \emph{live} while $I(k)=1$, that is, while $|k|<4m$. The new mode is an integer in $\cB_{\ell+1}$, because $c_{\ell+1}/4=mc_\ell$ and $2mc_\ell+(c_{\ell+1}-c_\ell)m+c_{\ell+1}/4\le2mc_{\ell+1}$. Finally, \eqref{eq:offset} gives $W<\Delta_{\ell,b,r}<3W$, and $W>d+u+1$, so the waiting chain, of length $\Delta_{\ell,b,r}-d-u-1$, exists. The states built in (b) and (c) for a group $x=(\ell,b,k)$, from its root up to the root of the next group or up to $s_\perp$, belong to $x$, and \emph{layer}~$\ell$ consists of the states of all groups $(\ell,b,k)$. By the bounds on $\Delta_{\ell,b,r}$, an episode spends between $W$ and $3W$ actions in each active layer.
	
	\begin{remark}\label{rem:shared}
		The mode can depend on the reset context through the reports. Even so, under truthful reports $r=j$ the update \eqref{eq:update} gives $b_\ell=b_0-j(c_\ell-c_0)-\frac14\sum_{h=1}^\ell c_h$ at layer $\ell$, so the $m$ contexts reach translates of $\{B,\dots,2B-1\}$ that differ by at most $(m-1)c_\ell\le B/10$ and share at least $0.9B$ modes. At any such mode the same scores are reachable for every context, since every sign vector has positive probability under every arm law (\cref{sec:labels}). Making a separate copy of each group for each context would multiply the state count by a factor of order $m$, reducing the bound of \cref{thm:main} to order $\sqrt{SAK\ln(m)/m}$.
	\end{remark}
	
	\subsection{Labels}\label{sec:labels}
	
	It remains to specify the laws $\mu_{x,i}$ of the arm pulls, the only unknown part of the instances. Fix $\gamma\in(0,m^{-4}]$; its value is chosen in \eqref{eq:gamma}. Let $\mu_0$ be the uniform law on $\{-1,1\}^m$ and, for $j\in[m]$, let $\mu_j(y)=2^{-m}(1+\gamma y_j)$. Under $\mu_j$ the coordinates are independent fair signs, except that coordinate $j$ has mean $\gamma$. Each arm $(x,i)$ carries a label $\Lambda_{x,i}\in\{0,1,\dots,m\}$ and draws from $\mu_{x,i}=\mu_{\Lambda_{x,i}}$, so that
	\begin{equation}\label{eq:arm-mean}
		\E_{y\sim\mu_{x,i}}\,y_r=\gamma\,\ind\{\Lambda_{x,i}=r\}.
	\end{equation}
	An arm with label $j\ge1$ is \emph{good} for context $j$. We write $M_\Lambda$ for the resulting MDP and $\Pi$ for the prior under which the labels are independent with $\Pi(\Lambda_{x,i}=j)=1/N_A$ for each $j\in[m]$ and $\Pi(\Lambda_{x,i}=0)=1-m/N_A$. On average, then, each group has one good arm for each context. In the lower bound the learner is told everything except $\Lambda$.
	
	\subsection{Counting states}\label{sec:counting}
	
	Finally, we count the states. As anticipated in \cref{sec:overview}, the leaves of the active groups make up a constant fraction of them, so that $SA$ and $DN_A$ are of the same order.
	
	\begin{lemma}[Size]\label{lem:size}
		The state set and the horizon depend only on $m$. The number $S$ of states satisfies $DN\le S\le(33L+12)BmN+2$, so $S\ge N\ge2^{192}$ and $(S+1)A\le100LBmN_A$. Moreover $H\le3m^2W$, $H^8\le S$, and $\ln\ln\ln S=(2+o(1))\ln m$ as $m\to\infty$.
	\end{lemma}
	
	\begin{proof}
		The arm tree of an active group has $2N-1$ states. The $A$ actions at each of its leaves all lead into the same $2^m$ states $\sigma(x,y)$, one for each sign vector, and each of these roots a report tree with $m-1$ internal states and $m$ waiting chains of fewer than $3W$ states each. As $2^m,m\le W$, an active group uses at most $2N-1+2^mm(1+3W)\le3N$ states. A terminal group uses at most $m(1+3W)\le N$ states, and there are at most $1.2B(8m+1)\le11Bm$ terminal groups. The reset chains use at most $2W\cdot Bm(2m+1)\le BmN$ states. Adding $s_0$ and $s_\perp$ and using \eqref{eq:D} gives the upper bound, and the lower bound holds because the $DN$ leaves of the arm trees are distinct states. Moreover $N=W^8\ge R^8\ge2^{192}$, because $R=16m\ge2^{24}$. Since $S+1\le(33L+12)BmN+3\le100LBmN$, multiplying by $A$ gives $(S+1)A\le100LBmN_A$.
		
		Next, $H=1+2W(L+2)\le3m^2W$. Since $L=m^2\ge16$, we have $(3m^2)^8\le(4m)^{16}\le B\le D$, hence $H^8\le(3m^2)^8N\le DN\le S$. Finally, $N\le S\le N^2$, $\ln N=8(2.1B+2)\ln(16m)$ and $\ln B=m^2\ln(4m)+\ln(20m)$, which give the last claim.
	\end{proof}
	
	\section{Proof of \texorpdfstring{\cref{thm:main}}{Theorem 1.2}}\label{sec:proof}
	
	The proof compares a learner with an informed policy that knows the labels. By \cref{lem:clock}, a report above the current context loses the final reward, and a report below it moves the episode to the smaller context. \Cref{lem:value,lem:decomp} show that truthful reporting, that is, always reporting the context, is optimal and bound the value of any policy in terms of the number $Z$ of layers at which it pulls a good arm while its score is live and all its earlier reports are truthful. Using \cref{lem:search}, we show in \cref{prop:one-episode} that the informed policy has a much larger expected count than the learner. In \cref{sec:proof-main} we use this difference to prove both bounds in \eqref{eq:main} on one fixed instance.
	
	As usual for minimax lower bounds, we draw the labels from the prior $\Pi$ and bound the regret on average over $\Lambda$. By \cref{lem:decomp}, for every $\Lambda$,
	\[
	\Reg(K)\ \ge\ \frac{\gamma}{32m}\sum_{t=1}^K\bigl(\E^{\pi^\Lambda}Z-\E^{\pi_t}Z\bigr),
	\]
	where $\E^\pi Z$ is the expected count in a fresh episode under $\pi$, and \cref{prop:one-episode} shows that, on average over $\Lambda$, the first expectation exceeds $0.59L$ while the second is below $0.006L$. The regret is therefore of order $KL\gamma/m$, which is of order $\sqrt{SAK\ln m}$ for the choice of $\gamma$ in \eqref{eq:gamma}. \Cref{lem:fixed} turns this average into a bound on one fixed instance that holds both in expectation and with probability $11/12$.
	
	Throughout, $m$, $A$ and the family $\{M_\Lambda\}$ are fixed. Expectations over an episode are under $M_\Lambda$ for the $\Lambda$ at hand, and when $\Lambda$ is random it has law $\Pi$.
	
	\subsection{Which episodes are rewarded}
	
	We call the visit to the root of the group at layer $\ell$ the \emph{entry to layer $\ell$}.
	
	\begin{definition}\label{def:schedule}
		An entry to the root of a group $(\ell,b,k)$ is \emph{on schedule for context} $p\in[m]$ if the remaining time there is $T_{\ell,b,p}+\theta$ with $0\le\theta\le\frac14R^{b+c_\ell(p+1)}$.
	\end{definition}
	
	The slack $\theta$ is thus at most a quarter of the gap to the next target; for $p=m$ the bound refers to a formal next gap. An entry is on schedule for at most one $p$, since the next target lies a full gap above $T_{\ell,b,p}$, and we call this $p$ the \emph{current context} of the episode. The idea of the next lemma is that this slack absorbs every smaller offset, so a lower report keeps the episode on schedule, whereas a higher report costs at least a full gap, and that time can never be made up.
	
	\begin{lemma}[Clock]\label{lem:clock}
		Consider an episode with context $j$, and let $r_\ell$ be the report and $k_\ell$ the score at layer $\ell$.
		\begin{enumerate}[leftmargin=*,label=(\alph*)]
			\item Every layer is reached and every report can be made.
			\item Suppose the entry to layer $\ell$ is on schedule for $p$. If $\ell<L$ and $r_\ell\le p$, the entry to layer $\ell+1$ is on schedule for $r_\ell$. If $\ell<L$ and $r_\ell>p$, the episode receives no reward. If $\ell=L$, the episode receives $F(r_L,k_L)$ if $r_L\le p$ and nothing otherwise.
		\end{enumerate}
		In particular, since the entry to layer $0$ is on schedule for $j$, the episode is rewarded if and only if $j\ge r_0\ge r_1\ge\dots\ge r_L$, and then $G=F(r_L,k_L)$.
	\end{lemma}
	
	\begin{proof}
		(a) Layer $0$ is entered with remaining time $T_{0,b_0,j}\ge P_0=2W(L+1)$, and each active layer lasts $\Delta_{\ell,b,r}<2W+2W/R^3$ actions. Hence every active layer is entered with more than $3W$ actions left, and the terminal root with more than $2W-2LW/R^3>W>u$, whatever the reports.
		
		(b) Suppose the entry to layer $\ell<L$ has remaining time $T_{\ell,b,p}+\theta$, and write $r=r_\ell$. By \eqref{eq:duration} the next entry has remaining time $T_{\ell+1,b',r}+\theta'$ with $\theta'=\theta+T_{\ell,b,p}-T_{\ell,b,r}$. Everything rests on the following consequence of \eqref{eq:update}: for every integer $q$,
		\begin{equation}\label{eq:exponents}
			b'+c_{\ell+1}q=b+c_\ell r+c_{\ell+1}(q-r)-\tfrac14c_{\ell+1}\quad
			\begin{cases}\le b, & q\le r,\\ \ge b+c_\ell(r+3m), & q>r.\end{cases}
		\end{equation}
		So at the next layer the offsets of the contexts $q\le r$ are all below $mR^b$, while the gap above $r$ is at least $R^{b+c_\ell(r+3m)}$.
		
		Let first $r\le p$. Then $\theta'=\theta+\sum_{q=r+1}^{p}R^{b+c_\ell q}$ lies in $[0,(m+\frac14)R^{b+c_\ell(m+1)}]$, while by \eqref{eq:exponents} a quarter of the next gap is $\frac14R^{b'+c_{\ell+1}(r+1)}\ge\frac14R^{b+c_\ell(m+1)+1}=4m\,R^{b+c_\ell(m+1)}$. So the next entry is on schedule for $r$.
		
		Let now $r>p$. Then $\theta'\le\theta-R^{b+c_\ell(p+1)}\le-\frac34R^{b+2c_\ell}$. Each of the fewer than $m$ terms of $O_{\ell+1,b',r}$ is at most $R^b$, so $O_{\ell+1,b',r}<mR^b<\frac34R^{b+2c_\ell}$, and the next entry has fewer than $P_{\ell+1}$ actions left. We say that the episode is \emph{late}. Lateness persists, because every active layer lasts at least $2W$ actions: $\Delta_{\ell,b,1}=2W$, and for $r\ge2$ we have $O_{\ell,b,r}\ge R^{b+2c_\ell}>O_{\ell+1,b',r}$. A late episode therefore enters the terminal root with fewer than $P_L=2W\le T_{L,b,r}$ actions left, whatever the final report, and it receives no reward.
		
		It remains to treat the terminal layer. An entry with remaining time $T_{L,b,p}+\theta$ is rewarded for the report $r$ if and only if $T_{L,b,p}+\theta\ge T_{L,b,r}$. This holds for $r\le p$, and it fails for $r>p$ because then $T_{L,b,r}-T_{L,b,p}\ge R^{b+c_L(p+1)}>\theta$.
	\end{proof}
	
	\subsection{Optimality of truthful reports}
	
	\begin{lemma}[Value of an entry on schedule]\label{lem:value}
		Fix $\Lambda$. For an entry to a group $(\ell,b,k)$ that is on schedule for $p$, let $\bar V$ be the largest expected final reward achievable from this entry on. Then
		\begin{equation}\label{eq:value}
			F(p,k)\ \le\ \bar V\ \le\ F(p,k)+\frac{(L-\ell)\gamma}{32m}.
		\end{equation}
		Moreover, if $\ell<L$, then once the sign vector $y$ of this layer has been revealed, every continuation that reports some $r\ne p$ at this layer has conditional expected final reward at most $F(p,k+I(k)y_p)-5/(32m)$.
	\end{lemma}
	
	\begin{proof}
		We argue by backward induction on $\ell$. For $\ell=L$, \cref{lem:clock}(b) gives the final reward $F(r,k)$ for $r\le p$ and $0$ for $r>p$, so $\bar V=F(p,k)$. Let $\ell<L$ and assume \eqref{eq:value} at layer $\ell+1$. Once $y$ is revealed, the report $p$ leads to an entry on schedule for $p$ with score $k+I(k)y_p$, worth at least $F(p,k+I(k)y_p)$. A report $r<p$ leads to an entry on schedule for $r$, worth at most
		\[
		F\bigl(r,k+I(k)y_r\bigr)+\frac{(L-\ell-1)\gamma}{32m}\ \le\ F\bigl(p,k+I(k)y_p\bigr)-\frac{8-2-1}{32m},
		\]
		because lowering the report lowers the baseline by at least $1/(4m)=8/(32m)$, switching coordinates raises the score term by at most $2/(32m)$, and $L\gamma\le m^{-2}<1$. A report $r>p$ yields no reward, and $F\ge3/8>5/(32m)$. This proves the second claim. An optimal continuation therefore reports $p$, and $\bar V$ is the largest, over the arms $(x,i)$ of the group, of the expected value of the next entry when $y\sim\mu_{x,i}$. By the induction hypothesis and \eqref{eq:arm-mean}, which gives $\E\,y_p\in[0,\gamma]$, this lies between $F(p,k)$ and $F(p,k)+\gamma/(32m)+(L-\ell-1)\gamma/(32m)$.
	\end{proof}
	
	We now bound the value of a policy that need not report truthfully. If its first false report occurs at an active layer, \cref{lem:value} bounds the expected final reward by the reward for the reset context $j$ and the score that reporting $j$ at that layer would give. This lets us stop counting pulls at that layer.

	For an episode with reset context $j$, let $\rho$ be the first layer $\ell\in\{0,\dots,L\}$ with $r_\ell\ne j$, and $\rho=L+1$ if there is none. For $\ell<L$ let $x_\ell=(\ell,b_\ell,k_\ell)$ be the group, $(x_\ell,i_\ell)$ the arm and $y_\ell$ the sign vector at layer $\ell$, and set
	\begin{equation}\label{eq:Z}
		U_\ell=\ind\{\rho\ge\ell\}\,I(k_\ell),\qquad Z=\sum_{\ell<L}U_\ell\,\ind\{\Lambda_{x_\ell,i_\ell}=j\}.
	\end{equation}
	Thus $Z$ counts a good pull for $j$ whenever the score is live and every \emph{earlier} report equals $j$. The pull at layer $\rho$ itself can count. This is essential because the learner sees $y_\ell$ before choosing $r_\ell$. For instance, it could report $j$ only when $y_{\ell,j}=1$. Counting only pulls with $r_\ell=j$ would then exclude every negative sign.
	
	\begin{lemma}[Regret decomposition]\label{lem:decomp}
		Fix $\Lambda$ and a policy $\pi$. Then $V^\pi(M_\Lambda)\le\E F(j,k_0)+\frac{\gamma}{32m}\,\E^\pi Z$, with equality if $\pi$ always reports the context. Consequently
		\begin{equation}\label{eq:decomp}
			V^*(M_\Lambda)-V^\pi(M_\Lambda)\ \ge\ \frac{\gamma}{32m}\bigl(\E^{\pi^\Lambda}Z-\E^\pi Z\bigr),
		\end{equation}
		where the \emph{informed policy} $\pi^\Lambda$ always reports the context and, at each active layer, selects the first arm of the current group that is good for the context (arm $1$ if there is none).
	\end{lemma}
	
	\begin{proof}
		Let $\cH_\ell$ be the history through the choice of the arm at layer $\ell$, just before the sign vector is drawn, and $\cH_\ell^+$ the history through the choice of the report. For each active layer $\ell<\rho$ the entry is on schedule for $j$ and $k_{\ell+1}=k_\ell+I(k_\ell)y_{\ell,j}$. On $\{\rho=\ell\}$ with $\ell<L$, \cref{lem:value} gives
		\[
		\E[G\mid\cH_\ell^+]\le F(j,k_\ell+I(k_\ell)y_{\ell,j}).
		\]
		If $\rho\ge L$, then $G\le F(j,k_L)$ by \cref{lem:clock}. Since $F$ is affine in the score, in both cases the upper bound is
		\[
		F(j,k_0)+\frac1{32m}\sum_{\ell<L}U_\ell\,y_{\ell,j}.
		\]
		Each event $\{\rho=\ell\}$ with $\ell<L$ is determined by $\cH_\ell^+$. Taking expectations on these events and on $\{\rho\ge L\}$ therefore gives
		\[
		\E G\le\E F(j,k_0)+\frac1{32m}\sum_{\ell<L}\E[U_\ell\,y_{\ell,j}].
		\]
		Now $U_\ell$ and the arm $(x_\ell,i_\ell)$ are both determined by $\cH_\ell$, so \eqref{eq:arm-mean} gives
		\[
		\E[U_\ell\,y_{\ell,j}\mid\cH_\ell]
		=U_\ell\,\E[y_{\ell,j}\mid\cH_\ell]
		=\gamma U_\ell\ind\{\Lambda_{x_\ell,i_\ell}=j\}.
		\]
		Substituting and using \eqref{eq:Z} proves the bound on $V^\pi(M_\Lambda)$. Under truthful reporting $\rho=L+1$ and $G=F(j,k_L)$, so the bound holds with equality. Applying this equality to $\pi^\Lambda$ and using $V^*\ge V^{\pi^\Lambda}$ gives \eqref{eq:decomp}.
	\end{proof}

	\subsection{Query procedures}
	
	Before episode $t$, everything the learner knows about the labels comes from the arm pulls of the first $t-1$ episodes. We therefore ask what any procedure can learn from a given number of arm pulls, made in any order. The uncertainty about which coordinate an arm biases enters the proof only through the next lemma. To state it, we draw all arm outcomes in advance, as in the reward-stack model of bandits~\citep[\S4.6]{lattimore2020bandit}: given $\Lambda$, each arm $a=(x,i)$ carries an independent sequence $Y_a^{(1)},Y_a^{(2)},\dots$ of i.i.d.\ draws from $\mu_{\Lambda_a}$, which we call its \emph{tape}. A \emph{query procedure} queries arms one at a time. A query to $a$ returns the next unused draw of $a$, and the arm to query is chosen from the previous answers and from randomness $\omega$ independent of $\Lambda$ and of the tapes. We write $Q$ for the (random) number of queries. The lemma says that a query procedure which ends by guessing a good arm for every group--context pair gets only a small fraction of its guesses right unless $Q$ is of order $DN_A\ln(m)/\gamma^2$.
	
	\begin{lemma}[Searching for good arms]\label{lem:search}
		Let $\Lambda\sim\Pi$. Suppose that a query procedure, after its queries, outputs a guess $\hat\imath(x,j)\in[N_A]$ for every $(x,j)\in\cX\times[m]$, using its answers and $\omega$. Let $J$ be the number of correct guesses, that is, of pairs with $\Lambda_{x,\hat\imath(x,j)}=j$, and let $n=\lfloor0.1\ln(m)/\gamma^2\rfloor$. Then
		\begin{equation}\label{eq:search}
			\frac{\E J}{Dm}\ \le\ \frac{\E Q}{DN_A(n+1)}+\frac{m}{N_A}+\frac12m^{-0.45}.
		\end{equation}
	\end{lemma}
	
	\begin{proof}
		We look at one arm at a time. Unless an arm is queried more than $n$ times, its answers barely reveal whether its label is nonzero, so it is named in a guess about as often as an arm with label $0$.
		
		To make this precise, fix an arm $a=(x,i)$ and let $E_a$ be the event that $a$ is queried more than $n$ times or is named as a guess $\hat\imath(x,j)$ for some $j$. Whether an $(n+1)$-st query to $a$ is issued is decided before it is answered, and if it is never issued the run sees only $Y_a^{(1:n)}=(Y_a^{(1)},\dots,Y_a^{(n)})$ from the tape of $a$. Hence $E_a$ is a function of $Y_a^{(1:n)}$, of the other tapes and of $\omega$, and the last two are independent of $\Lambda_a$ and of the tape of $a$.
		
		Given $\Lambda_a=0$, we have $Y_a^{(1:n)}\sim\mu_0^{\otimes n}$. Given $\Lambda_a\ne0$, the label is uniform on $[m]$, so $Y_a^{(1:n)}\sim\bar\mu=\frac1m\sum_{j=1}^m\mu_j^{\otimes n}$. Since $\E_{y\sim\mu_0}[(1+\gamma y_j)(1+\gamma y_{j'})]=1+\gamma^2\ind\{j=j'\}$,
		\[
		\chi^2\bigl(\bar\mu\,\big\|\,\mu_0^{\otimes n}\bigr)=\frac1{m^2}\sum_{j,j'=1}^m\bigl(1+\gamma^2\ind\{j=j'\}\bigr)^n-1=\frac{(1+\gamma^2)^n-1}{m}\le\frac{e^{n\gamma^2}-1}{m}\le m^{-0.9},
		\]
		and by \cref{lem:tv}(b) the total variation distance between the two laws is at most $\frac12\sqrt{\chi^2}\le\frac12m^{-0.45}$. Therefore, by \cref{lem:tv}(a), $\Pr(E_a\mid\Lambda_a\ne0)\le\Pr(E_a\mid\Lambda_a=0)+\frac12m^{-0.45}$, and since $\Pr(E_a)$ is a convex combination of the two conditional probabilities, $\Pr(E_a\mid\Lambda_a\ne0)\le\Pr(E_a)+\frac12m^{-0.45}$.
		
		A correct guess for $(x,j)$ names an arm $a$ with $\Lambda_a=j\ne0$ on which $E_a$ holds, and distinct correct guesses name distinct arms. On every run at most $Q/(n+1)+Dm$ arms satisfy $E_a$. Summing over the $DN_A$ arms,
		\[
		\E J\le\sum_a\Pr(\Lambda_a\ne0,\,E_a)=\frac{m}{N_A}\sum_a\Pr(E_a\mid\Lambda_a\ne0)
		\le\frac{m}{N_A}\Bigl(\frac{\E Q}{n+1}+Dm+\frac{DN_A}{2}m^{-0.45}\Bigr),
		\]
		and dividing by $Dm$ gives \eqref{eq:search}.
	\end{proof}
	
	\subsection{Regret in a single episode}
	
	We now fix the bias. For an information budget $K_0\ge K_m(A)$ we take
	\begin{equation}\label{eq:gamma}
		K_m(A)=\frac{10^{-5}}{2}Bm^9N_A\ln m,\qquad
		\gamma=\sqrt{\frac{10^{-5}BmN_A\ln m}{2K_0}}\ \le\ m^{-4}.
	\end{equation}
	This is the choice made in \cref{sec:overview}: since $D\asymp LBm$ by \eqref{eq:D}, the bias $\gamma$ is a small constant times $\sqrt{DN_A\ln(m)/(K_0L)}$. The budget $K_0$ bounds the expected number of episodes in which the learner observes arm pulls. It is $K$ in the proof of \cref{thm:main} and $\tau K$ in the proof of \cref{cor:cvar}.

	We write $\E^\pi_\Lambda Z$ for $\E^\pi Z$ of \cref{lem:decomp} with the labels made explicit. This expectation holds $\Lambda$ and $\pi$ fixed and averages over a fresh episode of $M_\Lambda$ under $\pi$. The reset, transitions and action draws use fresh randomness independent of the labels and the query procedure. In $\E\,\E^\pi_\Lambda Z$ the outer expectation averages over the labels and all the randomness used to choose $\pi$.
	
	\begin{proposition}[Good arms in one episode]\label{prop:one-episode}
		Let $\Lambda\sim\Pi$ and $K_0\ge K_m(A)$. Consider a query procedure with $\E Q\le LK_0$. Let $\cG$ be the $\sigma$-field generated by its seed $\omega$ and its sequence of queries and answers, and let $\pi$ be a $\cG$-measurable choice of policy with independent randomness for its action draws. Then
		\[
		\E\,\E^{\pi^\Lambda}_\Lambda Z>0.59L,\qquad
		\E\,\E^\pi_\Lambda Z<0.006L.
		\]
	\end{proposition}
	
	Recall that a pull counts toward $Z$ if the arm is good for the context, the score is live and all earlier reports are truthful. On average, fewer than $0.6\%$ of the learner's pulls count, compared with more than $59\%$ of the informed policy's pulls.
	
	\begin{proof}
		We begin with the informed policy. Under $\pi^\Lambda$ we have $U_\ell=I(k_\ell)$ and $k_{\ell+1}=k_\ell+I(k_\ell)y_{\ell,j}$. Although $\pi^\Lambda$ knows all the labels, its choices before reaching the root of $x_\ell$ use only labels of earlier layers. Under $\Pi$, given the history up to this root, the labels of $x_\ell$ therefore still have their prior law. With probability $1-(1-1/N_A)^{N_A}\ge1-e^{-1}$ the group contains a good arm for $j$, and $\pi^\Lambda$ then selects one.
		
		To bound the probability that the score has frozen by layer $\ell$, fix $\Lambda$ for the moment. Let $\eta_h=I(k_h)\bigl(y_{h,j}-\E[y_{h,j}\mid\cH_h]\bigr)$ and $\Xi_\ell=\sum_{h<\ell}\eta_h$. Given $\cH_h$, the increment $\eta_h$ has mean zero and second moment at most $1$, so \cref{lem:martingale} gives $\E\,\Xi_\ell^2\le\ell$. The drift $k_\ell-k_0-\Xi_\ell$ lies in $[0,\ell\gamma]$ by \eqref{eq:arm-mean}. If $I(k_\ell)=0$, then $|k_\ell-k_0|\ge3m$ since $k_0\in[-m,m]$, so $|\Xi_\ell|\ge3m-L\gamma$. By Chebyshev's inequality,
		\[
		\Pr\bigl(I(k_\ell)=0\bigr)\le\frac{\ell}{(3m-L\gamma)^2}\le\frac{\ell}{L(3-m^{-3})^2}\le\frac{\ell}{8L},
		\]
		since $L=m^2$ and $\gamma\le m^{-4}$. This holds for every $\Lambda$. Summing over $\ell<L$, we see that the score is live at more than $15L/16$ layers on average. Since $I(k_\ell)$ is known at the root of $x_\ell$, averaging over the labels gives
		\[
		\E\,\E^{\pi^\Lambda}_\Lambda Z\ \ge\ (1-e^{-1})\sum_{\ell<L}\Pr\bigl(I(k_\ell)=1\bigr)
		\ >\ \frac{15}{16}(1-e^{-1})L\ >\ 0.59L.
		\]
		
		For the learner we argue in three steps. We first replace the biased sign vectors by fair ones, which makes the trajectory independent of the labels given $\cG$. An episode with fair signs spreads its visits thinly over the group--context pairs, and this lets us turn a policy that often pulls good arms into a procedure that guesses good arms, to which \cref{lem:search} applies.
		
		\emph{Step 1: fair signs.} Let $Z^\refep$ be $Z$, computed with the true labels, on a \emph{reference episode} that runs $\pi$ like the fresh episode but replaces every sign vector by an independent draw from $\mu_0$. Fix $\Lambda$ and condition on $\cG$. The reset has the same law in the two episodes, and at any given history the learner uses the same distribution over actions. At each pull the probability of the observed sign vector is at most $1+\gamma$ times its probability under $\mu_0$. Thus any given trajectory is at most $(1+\gamma)^L$ times as likely in the fresh episode as in the reference episode. On this trajectory $Z$ and $Z^\refep$ agree, since we use the same labels to compute both. As $Z\ge0$ and $(1+\gamma)^L\le e^{L\gamma}\le e^{1/m^2}$, averaging gives
		\begin{equation}\label{eq:ref}
			\E\,\E^\pi_\Lambda Z\le e^{1/m^2}\E Z^\refep.
		\end{equation}
		
		\emph{Step 2: rare visits.} For $x=(\ell,b,k)\in\cX$ and $j\in[m]$, let $A_{xj}$ be the event that the reference episode has context $j$, visits $x$ at layer $\ell$ and has $U_\ell=1$. We claim that $v_{xj}=\Pr(A_{xj}\mid\cG)\le1/(Bm(2m+1))$. Since the signs are fair whatever arm is pulled, we may draw one vector $y_h$ for each layer in advance and condition on all these vectors. On $A_{xj}$ all earlier reports equal $j$ and the score has stayed live, since a frozen score stays frozen. Thus \eqref{eq:update} gives
		\[
		b=b_0-j(c_\ell-c_0)-\frac14\sum_{h=1}^\ell c_h,\qquad
		k=k_0+\sum_{h<\ell}y_{h,j}.
		\]
		For the given $x$, $j$ and sign vectors, at most one reset triple $(b_0,j,k_0)$ can therefore lead to $A_{xj}$. The triple is uniform over $Bm(2m+1)$ values and independent of $\cG$ and the sign vectors, which proves the claim.
		
		\emph{Step 3: from visits to guesses.} For each $(x,j)$ we use the policy's choice of arm on $A_{xj}$ to guess a good arm for context $j$ in group $x$. If $v_{xj}>0$, let $q_{xj}$ be the conditional law of the arm in the reference episode,
		\[
		q_{xj}(i)=\Pr(i_\ell=i\mid\cG,A_{xj}),\qquad i\in[N_A].
		\]
		If $v_{xj}=0$, take $q_{xj}$ to put all its mass on arm~$1$. Given $\cG$, we know $\pi$ and all transition laws of the reference episode. We can therefore compute these distributions by summing over the possible reference trajectories, even for groups the learner has never visited. We draw each guess $\hat\imath(x,j)$ from $q_{xj}$ using fresh randomness and no further queries.

		Conditional on $\cG$, the reference trajectory is independent of $\Lambda$, so conditioning further on $\Lambda$ leaves $v_{xj}$ and $q_{xj}$ unchanged. On $A_{xj}$ the pull counts toward $Z^\refep$ exactly when $\Lambda_{x,i_\ell}=j$. Splitting the count according to group, context and arm gives
		\[
		\E\bigl[Z^\refep\bigm|\cG,\Lambda\bigr]
		=\sum_{(x,j)\in\cX\times[m]}v_{xj}\sum_{i=1}^{N_A}q_{xj}(i)\,\ind\{\Lambda_{x,i}=j\}.
		\]
		The inner sum is the conditional probability that the guess for $(x,j)$ is correct. Thus step~2 gives $\E Z^\refep\le\E J/(Bm(2m+1))$, where $J$ is the number of correct guesses. We can apply \cref{lem:search} to the original query procedure followed by this guessing step. Since $n+1>0.1\ln(m)/\gamma^2$ and $\E Q\le LK_0$, \eqref{eq:gamma} and \eqref{eq:D} give
		\[
		\frac{\E Q}{DN_A(n+1)}<\frac{LK_0\gamma^2}{0.1\,DN_A\ln m}
		=\frac{5\cdot10^{-5}LBm}{D}\le6.25\cdot10^{-6}.
		\]
		Moreover $m/N_A\le m/N<10^{-6}$ and $\frac12m^{-0.45}\le2^{-10}$ for $m\ge2^{20}$, so \eqref{eq:search} gives $\E J/(Dm)<6.25\cdot10^{-6}+10^{-6}+2^{-10}<0.001$. With \eqref{eq:ref} and $D\le11LBm$ we conclude that
		\[
		\E\,\E^\pi_\Lambda Z\ \le\ e^{1/m^2}\frac{0.001\,Dm}{Bm(2m+1)}\ \le\ 0.0055e^{1/m^2}L\ <\ 0.006L.\qedhere
		\]
	\end{proof}
	
	\subsection{Summing over episodes}\label{sec:proof-main}
	
	A lower bound on the expected regret could come from a few runs with very large regret. To rule this out, we use the two estimates of \cref{prop:one-episode} separately. The constants in the next lemma allow us to pass to realized regret at the end of the proof.
	
	\begin{lemma}[A fixed instance]\label{lem:fixed}
		Let $\Lambda\sim\Pi$ and $K_0\ge K_m(A)$. Suppose that for each $t\in[K]$ the policy $\pi_t$ is chosen as in \cref{prop:one-episode}, with the same labels $\Lambda$ and budget $K_0$. Then there is a fixed $\Lambda$ for which
		\[
		\sum_{t=1}^K\bigl[V^*(M_\Lambda)-V^{\pi_t}(M_\Lambda)\bigr]\ \ge\ 1.02\,\frac{KL\gamma}{64m}
		\]
		both in expectation and with probability at least $11/12$.
	\end{lemma}
	
	\begin{proof}
		Put
		\[
		a_\Lambda=\frac1L\E^{\pi^\Lambda}_\Lambda Z,\qquad
		X=\frac1{KL}\sum_{t=1}^K\E^{\pi_t}_\Lambda Z,\qquad
		b_\Lambda=\E[X\mid\Lambda].
		\]
		For fixed $\Lambda$, $X$ is random only through the policies, which need not be independent. For every realization of the policies, summing \eqref{eq:decomp} over $t$ gives
		\[
		\sum_{t=1}^K\bigl[V^*(M_\Lambda)-V^{\pi_t}(M_\Lambda)\bigr]
		\ \ge\ \frac{KL\gamma}{32m}(a_\Lambda-X).
		\]
		By \cref{prop:one-episode}, $\E a_\Lambda>0.59$ and $\E b_\Lambda=\E X<0.006$, so
		\[
		\E[a_\Lambda-12b_\Lambda]>0.59-12\cdot0.006>0.51.
		\]
		Fix a labeling $\Lambda$ with $a_\Lambda-12b_\Lambda>0.51$. Then $a_\Lambda-b_\Lambda>0.51=1.02/2$, which gives the claimed bound in expectation. Since $X\ge0$, Markov's inequality gives
		\[
		\Pr\bigl(X\ge a_\Lambda-0.51\mid\Lambda\bigr)
		\ \le\ \frac{b_\Lambda}{a_\Lambda-0.51}\ <\ \frac1{12}.
		\]
		On the complementary event $a_\Lambda-X>0.51$, so the same bound holds with probability at least $11/12$ on this instance.
	\end{proof}
	
	\begin{proof}[Proof of \cref{thm:main}]
		Let $K\ge K_m(A)$ and take $K_0=K$ in \eqref{eq:gamma}. Fix a learner and draw $\Lambda\sim\Pi$. We draw the arm outcomes from the tapes, so that the $h$-th pull of arm $a$, counted over all episodes, returns $Y_a^{(h)}$. This does not change the law of the interaction. Before episode $t$, a query procedure can reproduce the learner's information by replaying the first $t-1$ episodes. It simulates the known transitions and, whenever the learner pulls an arm at a leaf of an arm tree, queries that arm. The reset triples and the learner's randomness play the role of $\omega$. Each episode has at most $L$ pulls, so $Q\le(t-1)L\le LK_0$, and every $\pi_t$ is chosen as in \cref{prop:one-episode}.
		
		\Cref{lem:fixed} now gives a fixed $\Lambda$ for which $\Reg(K)\ge1.02\,KL\gamma/(64m)$ both in expectation and with probability at least $11/12$. Using \eqref{eq:gamma}, the bound $SA\le100LBmN_A$ of \cref{lem:size} and $L=m^2$, we get
		\[
		\frac{KL\gamma}{64m}=\frac{L}{64m}\sqrt{\frac{10^{-5}BmN_AK\ln m}{2}}
		\ \ge\ \frac{\sqrt L}{64m}\sqrt{\frac{10^{-5}}{200}}\,\sqrt{SAK\ln m}
		=\kappa\sqrt{SAK\ln m}.
		\]
		This proves \eqref{eq:main}. To pass to realized regret, observe that given the past and the policy $\pi_t$, the return $G_t$ has mean $V^{\pi_t}(M_\Lambda)$. Thus the realized regret has the same expectation as $\Reg(K)$, and their difference
		\[
		\sum_{t=1}^K\bigl(V^*(M_\Lambda)-G_t\bigr)-\Reg(K)
		=\sum_{t=1}^K\bigl(V^{\pi_t}(M_\Lambda)-G_t\bigr)
		\]
		is a sum of martingale differences in $[-1,1]$. By the Azuma--Hoeffding inequality (\cref{lem:azuma}), this sum is at least $-3\sqrt K$ except with probability at most $e^{-9/2}$. Since $S\ge2^{192}>(150/\kappa)^2$ by \cref{lem:size}, we have $3\sqrt K\le0.02\kappa\sqrt{SAK\ln m}$. Hence with probability at least $11/12-e^{-9/2}>0.9$ both regrets are at least $\kappa\sqrt{SAK\ln m}$.
		
		Finally, since $10^{-5}m^6\ln m\ge200$, we have $K_m(A)\ge100LBmN_A\ge(S+1)A$, so the caps in \cref{conj:main} are inactive.
	\end{proof}
	
	\section{Proof of the CVaR corollary}\label{sec:cvar}
	
	Fix $\tau\in(0,1]$. We obtain $M_\Lambda^\tau$ from $M_\Lambda$ by adding a forced state $s_{\mathrm{pay}}$, which pays $1$ and moves to $s_\perp$, and by changing the transition of $s_0$: with probability $1-\tau$ it now moves to $s_{\mathrm{pay}}$, and with probability $\tau$ it draws a reset triple as before. We call the second case the \emph{active branch}. Nothing else changes, so $M_\Lambda^\tau\in\cM_{S+1,A,H}$ with $S$ from \cref{lem:size}, and still $(S+1)A\le100LBmN_A$ and $H^8\le S+1$. Since the other branch returns the largest possible value $1$, the lowest $\tau$-fraction of the return is exactly the active branch.
	
	\begin{lemma}[CVaR on the active branch]\label{lem:gadget}
		For every policy $\pi$, $V_\tau^\pi(M^\tau_\Lambda)=V^\pi(M_\Lambda)$. Hence $V_\tau^*(M^\tau_\Lambda)=V^*(M_\Lambda)$.
	\end{lemma}
	
	\begin{proof}
		On the active branch the histories of $M^\tau_\Lambda$ are those of $M_\Lambda$, so $\pi$ acts there as a policy for $M_\Lambda$, and conditionally on this branch the return has the law of the return $G_{\mathrm{act}}$ of $\pi$ in $M_\Lambda$. On the other branch $G=1$, and $(z-1)_+=0$ for $z\le1$. Hence, for $z\in[0,1]$,
		\[
		z-\frac1\tau\,\E(z-G)_+=z-\E(z-G_{\mathrm{act}})_+=\E\min\{z,G_{\mathrm{act}}\},
		\]
		which is nondecreasing in $z$. The supremum in \eqref{eq:cvar} is therefore attained at $z=1$ and equals $\E G_{\mathrm{act}}=V^\pi(M_\Lambda)$. Every policy for $M_\Lambda$ extends to $M_\Lambda^\tau$, which gives the second claim.
	\end{proof}
	
	\begin{proof}[Proof of \cref{cor:cvar}]
		Let $K\ge K_m(A)/\tau$ and take $K_0=\tau K$ in \eqref{eq:gamma}. Fix a learner and draw $\Lambda\sim\Pi$. The branch taken at $s_0$ is an independent coin in each episode, and episodes off the active branch involve only known transitions. As in \cref{sec:proof-main}, the information available before episode $t$ is therefore generated by a query procedure whose number of queries is at most $L$ times the number of active episodes before $t$, so $\E Q\le L\tau(t-1)\le LK_0$.
		
		Write $\pi_t^{\mathrm{act}}$ for the restriction of $\pi_t$ to the active branch, a policy for $M_\Lambda$ that is defined before episode $t$ whether or not that episode takes the branch. By \cref{lem:gadget}, for every realization of the policies,
		\[
		\Reg_\tau(K)=\sum_{t=1}^K\bigl[V^*(M_\Lambda)-V^{\pi_t^{\mathrm{act}}}(M_\Lambda)\bigr].
		\]
		Applying \cref{lem:fixed} to these $K$ policies gives a fixed $\Lambda$ for which $\Reg_\tau(K)\ge1.02\,KL\gamma/(64m)$ both in expectation and with probability at least $11/12$. As in \cref{sec:proof-main}, now with $S+1$ states,
		\[
		\frac{KL\gamma}{64m}=\frac{L}{64m}\sqrt{\frac{10^{-5}BmN_AK\ln m}{2\tau}}\ \ge\ \kappa\sqrt{\frac{(S+1)AK\ln m}{\tau}},
		\]
		and $K\ge K_m(A)/\tau\ge(S+1)A/\tau$ makes the caps in \cref{conj:cvar} inactive. This is \cref{cor:cvar}, with $S+1$ in the role of $S$.
	\end{proof}
	
	Apart from the extra state, $\tau$ enters only through the information budget $K_0=\tau K$: all $K$ policies contribute to the regret, but only the active episodes reveal anything about the labels.
	
	\section{Discussion}\label{sec:discussion}
	
	\Cref{thm:main} separates horizon-free tabular RL from contextual bandits both in expectation and at fixed confidence. For contextual bandits the two notions agree: Markov's inequality turns the expected bound $O(\sqrt{SAK})$ into a bound of the same order at any fixed confidence level, whereas \cref{thm:main} rules out such bounds for tabular RL in both senses.
	
	The separation is small, however. It grows only as $\sqrt{\ln\ln\ln S}$, while known upper bounds exceed our lower bound by polylogarithmic factors, so the sharp rate remains open. Closing this gap, by a stronger lower bound or a sharper upper bound, is a natural direction for future work. On the lower-bound side, the bottleneck is the clock. After each report $r$, it must make the offsets of the contexts up to $r$ negligible next to the gap above $r$, and this multiplies its spacing $c_\ell$ by $4m$ at every layer. Over the $L=m^2$ layers this forces $\ln\ln S\asymp m^2\ln m$, so the factor $\sqrt{\ln m}$ is only of order $\sqrt{\ln\ln\ln S}$. A more economical way of letting contexts share states could give a stronger bound.
	
	Two further questions remain open. The first concerns the additive term, on which \cref{thm:main} says nothing: it is open whether the $\Otil(S^8A^3)$ term of \citet{zhou2026asymptotically} can be removed while logarithmic factors are kept, or whether it must be large, as they suggest. The second is raised by \citet{zamir2026closing}, who list time-homogeneous transitions as a direction beyond their log-free bound, which normalizes each reward rather than the return. Our instances have returns at most $1$ but a long horizon, so they say nothing about log-free bounds that grow with $H$.
	
	\section*{Lean formalization}
	\addcontentsline{toc}{section}{Lean formalization}

	We have verified \cref{thm:main} and \cref{cor:cvar} using the Lean~4 proof assistant and its mathematical library Mathlib. The formal proofs allow the learner to use private randomness and the full history of observations. In each case, they show that for every such learner there is a single MDP on which both the expectation and probability bounds hold. The \href{https://github.com/ylcoldplayer/log-free-minimax-regret-tabular-rl}{accompanying GitHub repository} contains the Lean proofs and instructions for checking them.

	\bibliographystyle{plainnat}
	\bibliography{references}
	
	\appendix
	
	\section{Standard tools}\label{app:tools}
	
	For completeness we collect the standard facts from probability that our proofs use, in the form in which they are used. \Cref{lem:martingale} is used in the proof of \cref{prop:one-episode}, \cref{lem:tv} in the proof of \cref{lem:search}, and \cref{lem:azuma} in the proof of \cref{thm:main}. Besides these, the proofs use Markov's inequality and the elementary bounds $(1+x)^n\le e^{nx}$ and $(1-1/n)^n\le e^{-1}$ for $x\ge0$ and $n\ge1$.
	
	\begin{lemma}[Second moment of a martingale]\label{lem:martingale}
		Let $(\cF_h)_{h=0}^n$ be a filtration, and let $\eta_1,\dots,\eta_n$ be random variables such that $\eta_h$ is $\cF_h$-measurable, $\E[\eta_h\mid\cF_{h-1}]=0$ and $\E\eta_h^2\le1$ for each $h$. Then
		\[
		\E\Bigl(\sum_{h=1}^n\eta_h\Bigr)^2=\sum_{h=1}^n\E\eta_h^2\le n,
		\qquad
		\Pr\Bigl(\Bigl|\sum_{h=1}^n\eta_h\Bigr|\ge a\Bigr)\le\frac{n}{a^2}\quad\text{for every }a>0.
		\]
	\end{lemma}
	
	\begin{proof}
		For $h<h'$ the variable $\eta_h$ is $\cF_{h'-1}$-measurable, so $\E[\eta_h\eta_{h'}]=\E\bigl[\eta_h\,\E[\eta_{h'}\mid\cF_{h'-1}]\bigr]=0$. Expanding the square gives the identity, and Chebyshev's inequality gives the tail bound.
	\end{proof}
	
	\begin{lemma}[Total variation and $\chi^2$]\label{lem:tv}
		Let $\nu$ and $\nu'$ be laws on a finite set with $\nu'(w)>0$ for every $w$, and let
		\[
		\mathrm{TV}(\nu,\nu')=\frac12\sum_w\bigl|\nu(w)-\nu'(w)\bigr|,\qquad
		\chi^2(\nu\,\|\,\nu')=\sum_w\frac{\bigl(\nu(w)-\nu'(w)\bigr)^2}{\nu'(w)}=\sum_w\frac{\nu(w)^2}{\nu'(w)}-1.
		\]
		\begin{enumerate}[leftmargin=*,label=(\alph*)]
			\item For every function $f$ with values in $[0,1]$, $\bigl|\sum_wf(w)\nu(w)-\sum_wf(w)\nu'(w)\bigr|\le\mathrm{TV}(\nu,\nu')$. In particular, the probabilities that $\nu$ and $\nu'$ give to any event differ by at most $\mathrm{TV}(\nu,\nu')$.
			\item $\mathrm{TV}(\nu,\nu')\le\frac12\sqrt{\chi^2(\nu\,\|\,\nu')}$.
		\end{enumerate}
	\end{lemma}
	
	\begin{proof}
		(a) Since $\sum_w(\nu(w)-\nu'(w))=0$, the positive parts of the differences $\nu(w)-\nu'(w)$ sum to $\mathrm{TV}(\nu,\nu')$, and so do their negative parts. As $0\le f\le1$, the sum $\sum_wf(w)(\nu(w)-\nu'(w))$ therefore lies in $[-\mathrm{TV}(\nu,\nu'),\mathrm{TV}(\nu,\nu')]$.
		
		(b) By the Cauchy--Schwarz inequality,
		\[
		\sum_w\bigl|\nu(w)-\nu'(w)\bigr|=\sum_w\sqrt{\nu'(w)}\cdot\frac{|\nu(w)-\nu'(w)|}{\sqrt{\nu'(w)}}\le\Bigl(\sum_w\nu'(w)\Bigr)^{1/2}\chi^2(\nu\,\|\,\nu')^{1/2}=\sqrt{\chi^2(\nu\,\|\,\nu')}.\qedhere
		\]
	\end{proof}
	
	\begin{lemma}[Azuma--Hoeffding inequality \citep{hoeffding1963probability,azuma1967weighted}]\label{lem:azuma}
		Let $(\cF_t)_{t=0}^n$ be a filtration, and let $\eta_1,\dots,\eta_n$ be random variables such that $\eta_t$ is $\cF_t$-measurable, $\E[\eta_t\mid\cF_{t-1}]=0$ and $|\eta_t|\le1$ for each $t$. Then for every $\varepsilon>0$,
		\[
		\Pr\Bigl(\sum_{t=1}^n\eta_t\le-\varepsilon\Bigr)\le\exp\Bigl(-\frac{\varepsilon^2}{2n}\Bigr).
		\]
	\end{lemma}

\end{document}